\documentclass[conference]{IEEEtran}
\IEEEoverridecommandlockouts
\usepackage[T1]{fontenc}
\usepackage{amsmath,amssymb}
\usepackage{graphicx}
\usepackage{booktabs}
\usepackage[table]{xcolor}
\usepackage{algorithm}
\usepackage[noend]{algpseudocode}
\usepackage{cite}
\usepackage{url}
\usepackage[hidelinks]{hyperref}
\definecolor{dbq}{HTML}{FFF4D6}
\newcommand{\RedThree}{26--27}
\newcommand{\DpplThree}{0.01--0.06}
\newcommand{\RedTen}{38--40}
\newcommand{\DpplTen}{0.05--0.21}

\newcommand{\PcGain}{$-6.1$ to $-2.6$}
\newcommand{\PcGainCfour}{$-6.1$ to $-2.1$}

\newcommand{\PcComparisons}{20}
\newcommand{\GGain}{$-1.0$ to $1.3$}
\newcommand{\GGainCfour}{$-0.3$ to $1.1$}
\newcommand{\GGainGrouped}{$-5.4$ to $-2.1$}
\newcommand{\PcGainGrouped}{$-6.9$ to $-3.3$}
\newcommand{\ZsPc}{$-0.6$ to $+1.6$}
\newcommand{\ZsG}{$-2.1$ to $-0.2$}

\newcommand{\RtwoABC}{0.994}
\newcommand{\ErrABC}{4.2}
\newcommand{\MaxErrABC}{12.8}
\newcommand{\RtwoGroupedABC}{0.90}
\newcommand{\ErrGroupedABC}{6.4}
\newcommand{\AbcShrinkLo}{81}
\newcommand{\AbcShrinkHi}{87}
\newcommand{\NCircuits}{72}

\newcommand{\ZeroIntEight}{1.5}
\newcommand{\ZeroLamHundred}{28}
\newcommand{\ThreeBPc}{$-$3.1}

\newcommand{\ThreeBGGrouped}{$-$2.9}
\newcommand{\QatDigits}{0.830}
\newcommand{\QatPcDigits}{0.864}
\newcommand{\QatWiki}{$-$1.5}
\newcommand{\QatCfour}{$-$6.1}
\newcommand{\QatZs}{+0.7}
\newcommand{\FpZeroFive}{13.07}

\newcommand{\csd}{\mathrm{csd}}

\begin{document}

\title{Digit-Budget Quantization:\\Cheap Weights for Hardwired Language Models}

\author{\IEEEauthorblockN{Aditya Karan}
\IEEEauthorblockA{Independent Researcher}}

\maketitle

\begin{abstract}
Inference chips that build a network's weights directly into logic remove the memory wall, but they change what a weight costs:
multiplying by a constant takes one adder per non-zero digit of its canonical signed-digit (CSD) form, so different values of the
same bit-width have very different hardware costs. Post-training quantizers ignore this. We propose Digit-Budget Quantization
(DBQ), which rounds each weight to minimize squared error plus $\lambda$ times its CSD digit count inside GPTQ's error-compensation
loop, giving a single dial from accuracy to silicon cost. On four language models from 0.5B to 3B parameters, DBQ removes
\RedThree\% of int8's digits at a WikiText-2 perplexity cost of \DpplThree{} and \RedTen\% at \DpplTen. Synthesis of
\NCircuits{} circuits of real weights with logic optimization onto a 45\,nm library confirms the cost model ($R^2=\RtwoABC$).
At equal hardware cost, DBQ beats per-channel int4 in all \PcComparisons{} model, seed and corpus comparisons (\PcGain\%
perplexity). Against group-wise int4 it is level in a direct adder-tree design (\GGain\%), and ahead by 2--5\% in a design that
shares multipliers between equal weights. The advantage persists under quantization-aware training.
\end{abstract}

\section{Introduction}
Large-language-model inference at batch size one is limited by moving weights from memory, not by arithmetic. A new class of
chips removes the memory traffic by fixing the weights in silicon: Taalas' HC1 hardwires Llama~3.1~8B, reportedly with 3- to
6-bit weight formats, and its maker claims about 17,000 tokens per second for a single user~\cite{taalas2026}, and the Hardwired-Neurons LPU proposes embedding LLM weights in metal
layers~\cite{hnlpu2025}. Similar constant-weight logic is used for small networks on FPGAs~\cite{duarte2018hls4ml,umuroglu2020logicnets}
and in printed electronics~\cite{armeniakos2022cross,armeniakos2023codesign}.

When a weight is a fixed multiplicand, it is no longer a number in memory but a circuit. Multiplying by a constant reduces to
shifts, which are free wiring, and additions: one per non-zero digit of the constant's canonical signed-digit (CSD) form, minus
one~\cite{voronenko2007mcm}. Multiplying by 8 is free, by 7 ($8-1$) takes one subtractor, by 85 ($64+16+4+1$) takes three adders,
and by 0 nothing. Every widely used LLM quantizer~\cite{frantar2023gptq,lin2024awq} treats all values of a bit-width as equally
expensive, which is right for GPUs and leaves area on the table for hardwired chips.

We ask: given a trained model and a hardwired cost model, which quantized weights give the best accuracy for a given adder budget?
Our contributions:
\begin{itemize}
\item \textbf{Digit-Budget Quantization (DBQ)}: cost-aware rounding, $\arg\min_q (w/s-q)^2+\lambda\,\csd(q)$, placed inside GPTQ's
error compensation so that later weights absorb the error of snapping earlier ones to cheap values. One parameter $\lambda$
traces a continuous cost--accuracy curve. An exact lower-envelope form makes the rounding a single table lookup, so it also
works inside quantization-aware training.
\item \textbf{Cost models validated by synthesis.} We give adder-input counts for a direct adder-tree design and for the grouped
(distributive-law) design of HNLPU, and check both against \NCircuits{} synthesized circuits of real weights, with logic
optimization and mapping by ABC~\cite{brayton2010abc} onto a 45\,nm cell library.
\item \textbf{An equal-cost comparison with int4.} Every int4 value has at most two CSD digits, so int4 is already a cheap format
and the natural competitor, not int8. We compare against int4 and int3 at equal hardware cost on four models (0.5B--3B), three
calibration samples, two text corpora and five zero-shot tasks.
\end{itemize}
Choosing coefficients for their hardware cost is established for digital filters~\cite{voronenko2007mcm} and has been applied to
small hardwired MLPs~\cite{armeniakos2022cross,armeniakos2023codesign}. Concurrent work, TWIG~\cite{twig2026}, chooses signed
power-of-two terms per weight for circuit cost in a GPTQ-style pass and reports fewer additions than GPTQ at equal layer error on
five LLM weight matrices. Our contribution is the end-to-end evaluation this leaves open: whole models, accuracy beyond layer
error, an equal-cost comparison with int4, and synthesized silicon area for two circuit designs.

\section{Related Work}
\textbf{Hardwired and logic-based networks.} Armeniakos et al.\ approximate the coefficients of bespoke printed MLPs and SVMs
towards cheaper values~\cite{armeniakos2022cross,armeniakos2023codesign}; these networks have hundreds to thousands of weights
and are tuned by search or retraining. HNLPU~\cite{hnlpu2025} and the Immutable Tensor Architecture~\cite{ita2025} argue for LLM
weights fixed in silicon; HNLPU shares multipliers between equal FP4 weights, the grouped design we model in
Section~\ref{sec:cost}. Neither chooses the weight values. LogicNets~\cite{umuroglu2020logicnets}, LUTNet~\cite{wang2019lutnet},
hls4ml~\cite{duarte2018hls4ml} with HGQ~\cite{sun2024hgq}, and da4ml~\cite{da4ml2025} map networks to FPGA logic; da4ml optimizes
shift-add circuits for given weights and is complementary to DBQ.

\textbf{Cost-aware weight selection for LLMs.} The closest work is TWIG~\cite{twig2026} (October 2026), which represents weights as
trees of discrete decisions and, in one experiment, selects signed power-of-two terms per weight with a price on every non-zero
digit, using GPTQ-style column-wise error feedback, for chips whose weights are fixed at fabrication. It measures five weight
matrices of an 8B model at equal layer error, without end-to-end accuracy, an equal-cost int4 baseline, or synthesis. DBQ shares
the cost-aware-rounding idea; this paper's evidence is at the model and circuit level.

\textbf{Signed-digit and shift-add quantization.} Power-of-two and additive power-of-two
formats~\cite{elhoushi2021deepshift,li2020apot}, term-limited weights~\cite{kung2020term}, FPGA-friendly multipliers in
AddNet~\cite{faraone2020addnet}, and CSD approximations for CNNs~\cite{caxcnn,retrainless} restrict weights to cheap values with
a fixed budget, usually for CNNs on programmable accelerators. For LLMs, ShiftAddLLM~\cite{you2024shiftaddllm}, PoT-PTQ~\cite{potptq2025}
and fractional power-of-two quantization~\cite{fpot2026} fix a shift-add format. DBQ instead prices each value by its digit count
and lets every weight choose, inside error compensation. HALO~\cite{juneja2025halo} also prefers some values over others, for
critical-path delay in programmable multiply-accumulate units rather than area in hardwired logic.

\textbf{Post-training quantization.} GPTQ~\cite{frantar2023gptq}, building on OBQ~\cite{frantar2022obq}, quantizes a layer column
by column and updates the remaining columns with the inverse Hessian of the layer inputs; AWQ~\cite{lin2024awq} rescales salient
channels. Both optimize accuracy at a fixed bit-width. DBQ keeps GPTQ's compensation and changes only the rounding rule.

\section{Cost Model}\label{sec:cost}
Let a neuron compute $y=\sum_j q_j x_j$ with integer weights $q_j$ (the scale is applied once, at the output) and $b$-bit inputs.
With CSD, $q=\sum_k d_k 2^k$ with $d_k\in\{-1,0,1\}$ and no two adjacent non-zero digits, which minimizes the number of non-zero
digits $\csd(q)$ among signed-binary forms.

\textbf{Direct design.} Each product $q_jx_j$ contributes $\csd(q_j)$ shifted, possibly negated copies of $x_j$, and all copies of
all inputs feed one adder tree. The neuron then needs $N_{\mathrm{dir}}-1$ two-input adders, with
\begin{equation}
N_{\mathrm{dir}}=\textstyle\sum_j \csd(q_j)
\end{equation}
adder inputs. We report $N_{\mathrm{dir}}$ per weight (``digits per weight''). Zero weights are free.

\textbf{Grouped design.} Write $|q|=o\cdot 2^k$ with odd $o$. Inputs whose weights share an odd part are first summed into one
accumulator (shift and sign are free), and each accumulator is multiplied by $o$ once:
\begin{equation}
N_{\mathrm{grp}}=\#\{j: q_j\neq 0\}+\textstyle\sum_{o\in O}\csd(o),
\end{equation}
where $O$ is the set of distinct odd parts present in the scale unit (a row, or a group of 128 weights). This is the
distributive-law sharing of HNLPU~\cite{hnlpu2025}. Here every non-zero weight costs about one input, and DBQ's digit penalty is a
proxy: it favours zeros and a few odd parts.

Adders also widen as partial sums grow; both counts ignore this. Section~\ref{sec:synth} measures how well they predict
synthesized area.

\section{Digit-Budget Quantization}\label{sec:method}
\textbf{Cost-aware rounding.} With scale $s$ and grid $\{-Q,\dots,Q\}$ (we use the int8 grid, $Q=127$),
\begin{equation}
R_\lambda(w)=\arg\min_{|q|\le Q}\;(w/s-q)^2+\lambda\,\csd(q).
\end{equation}
The error is measured in quantization steps, so $\lambda$ means the same in every layer: $\lambda=0$ is round-to-nearest, and a
digit is dropped when doing so costs less than $\lambda$ squared steps of error. The hard budget ``at most $k$ digits'' is a
special case.

\textbf{Inside GPTQ.} GPTQ quantizes the columns of a weight matrix in order and, after each column, spreads its rounding error
over the remaining columns using the inverse Hessian $H^{-1}$, $H=2XX^\top$ of the layer inputs~\cite{frantar2023gptq}. GPTQ
accepts any rounding rule, so DBQ replaces round-to-nearest by $R_\lambda$ (Alg.~\ref{alg:dbq}). We keep GPTQ's act-order,
block size 128, 1\% damping, and per-channel max-abs scales fixed before quantization.

\begin{algorithm}[t]
\caption{DBQ inside GPTQ (one linear layer)}\label{alg:dbq}
\begin{algorithmic}[1]
\Require weights $W$, Hessian $H$, scales $s$, penalty $\lambda$
\State $U\gets\mathrm{Chol}((H+\delta I)^{-1})^\top$ \Comment{act-order permutation applied}
\For{each column $j$}
  \State $q_j\gets R_\lambda(W_{:,j}/s)$ \Comment{cost-aware rounding}
  \State $e\gets (W_{:,j}-s\,q_j)/U_{jj}$
  \State $W_{:,j+1:}\gets W_{:,j+1:}-e\,U_{j,j+1:}$ \Comment{compensation}
\EndFor
\State \Return $s\cdot q$
\end{algorithmic}
\end{algorithm}

\textbf{Exact fast rounding.} For a fixed $\lambda$, $R_\lambda$ minimizes $q^2+\lambda\,\csd(q)-2xq$ over $q$, a lower envelope
of lines in $x=w/s$. We compute the envelope's breakpoints once, so rounding a tensor is a single bucketize. The result matches
an exhaustive search (unit-tested). This makes $R_\lambda$ cheap enough for quantization-aware training (QAT) with a
straight-through estimator~\cite{bengio2013ste}, where the forward pass uses $s\,R_\lambda(W/s)$ and gradients pass through the
rounding.

\section{Experimental Setup}
\textbf{Models and data.} Qwen2.5-0.5B, Qwen2.5-1.5B, Qwen2.5-3B~\cite{qwen25} and TinyLlama-1.1B~\cite{zhang2024tinyllama}.
All linear layers inside the transformer blocks are quantized; embeddings and the output layer stay in full precision. GPTQ is
calibrated on 128 random 2048-token windows of WikiText-2 train~\cite{merity2017wikitext}, with three calibration seeds for the
robustness study. We report WikiText-2 test perplexity and C4~\cite{raffel2020c4} validation perplexity (256$\times$2048
tokens, as in GPTQ), and zero-shot accuracy on ARC-easy, ARC-challenge, HellaSwag (4,000 questions), PIQA and WinoGrande,
scored by answer log-likelihood as in lm-evaluation-harness~\cite{gao2024lmeval}. The small models run in float32; Qwen2.5-3B
is held in float16 with each block quantized in float32.

\textbf{Baselines.} Symmetric GPTQ int8 and int4 with per-channel scales, and int4 and int3 with one scale per group of 128
weights (g128). The g128 schemes need a per-group scale multiplication that we do not charge, which favours them.

\textbf{Equal-cost comparison.} For each baseline we interpolate the DBQ $\lambda$-curve linearly at the baseline's cost
(digits per weight, or $N_{\mathrm{grp}}$ per weight for the grouped design) and report the perplexity difference relative to the
baseline; negative values favour DBQ.

\textbf{Synthesis.} We generate combinational Verilog for (i) $64{\times}64$ slices of three Qwen2.5-0.5B layers under ten
schemes (30 circuits, 8-bit inputs, each output exactly as wide as its worst-case sum), and (ii) 18 full-fan-in neurons (896 or
4,864 inputs) under seven schemes in both designs (42 circuits). Simulation of 4,880 outputs, including worst-case inputs,
matched exact dot products. Circuits are synthesized with Yosys~\cite{wolf2013yosys} and optimized and mapped with
ABC~\cite{brayton2010abc} (\texttt{strash; dc2; map -a}) onto the Nangate 45\,nm Open Cell Library~\cite{nangate45};
we report cell area before placement and routing.

\section{Results}
\subsection{Digit count predicts silicon area}\label{sec:synth}
\begin{figure}[t]
\centering
\includegraphics[width=\columnwidth]{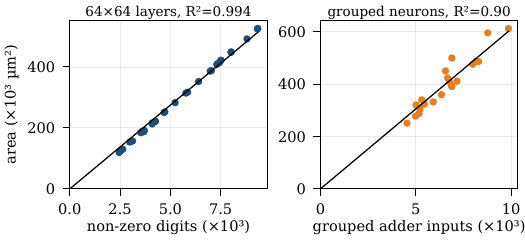}
\vspace{-6mm}
\caption{Cell area after ABC optimization and mapping (Nangate 45\,nm) against the cost counts of Section~\ref{sec:cost}.
Left: 30 $64{\times}64$ layers, direct design. Right: 21 neuron circuits, grouped design.}
\label{fig:area}
\end{figure}

Fig.~\ref{fig:area} plots optimized area against the cost counts. A line through the origin fits the $64{\times}64$ layers with
$R^2=\RtwoABC$ (mean error \ErrABC\%, worst \MaxErrABC\%), and the grouped neurons with $R^2=\RtwoGroupedABC$ (mean error
\ErrGroupedABC\%). ABC reduces every circuit to \AbcShrinkLo--\AbcShrinkHi\% of its unoptimized area and leaves the ranking of
schemes unchanged. Table~\ref{tab:synth} gives the area of each scheme relative to int8. Two observations matter for the rest of
the paper. First, int4 per-channel and DBQ at $\lambda{=}100$ have about the same area, so ``equal digits'' is a fair proxy for
equal silicon. Second, the grouped design cuts int8's area by more than half, which narrows the gap between all schemes.

\begin{table}[t]
\centering
\caption{Optimized area relative to int8 in the direct design (\%).}
\label{tab:synth}
\small
\begin{tabular}{lrrr}
\toprule
& $64{\times}64$ layers & \multicolumn{2}{c}{Whole neurons} \\
\cmidrule(lr){3-4}
Scheme & direct & direct & grouped \\
\midrule
int8 & 100.0 & 100.0 & 43.2 \\
\rowcolor{dbq}DBQ $\lambda{=}10$ & 59.3 & 58.6 & 39.2 \\
\rowcolor{dbq}DBQ $\lambda{=}30$ & 46.6 & -- & -- \\
\rowcolor{dbq}DBQ $\lambda{=}100$ & 34.1 & 32.5 & 30.5 \\
int4 g128 & 42.5 & -- & -- \\
int4 per-ch. & 34.7 & 34.6 & 30.9 \\
int3 g128 & 24.2 & -- & -- \\
\bottomrule
\end{tabular}
\end{table}

\subsection{Cost--accuracy trade-off}
\begin{figure*}[t]
\centering
\includegraphics[width=\textwidth]{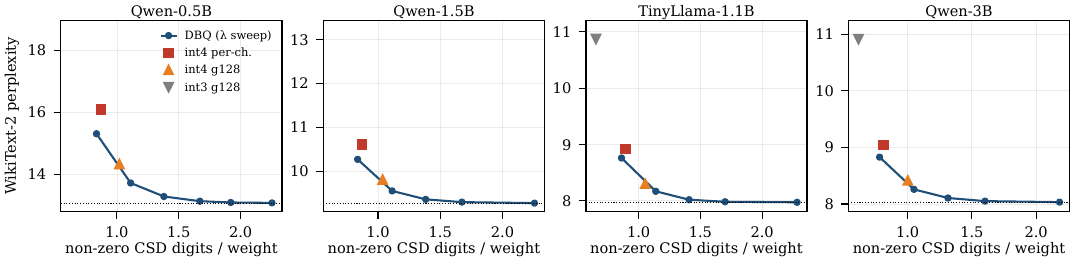}
\vspace{-6mm}
\caption{WikiText-2 perplexity against non-zero CSD digits per weight (direct-design cost), GPTQ, calibration seed 0. DBQ points
are int8 and $\lambda\in\{1,3,10,30,100,300\}$; dotted line: full precision. int3 g128 is off the scale for Qwen-0.5B and Qwen-1.5B (Table~\ref{tab:main}).}
\label{fig:curves}
\end{figure*}

Fig.~\ref{fig:curves} and Table~\ref{tab:main} show the $\lambda$ sweep. Small penalties remove many digits almost for free:
$\lambda{=}3$ removes \RedThree\% of int8's digits for \DpplThree{} perplexity, and $\lambda{=}10$ removes \RedTen\% for
\DpplTen. Larger penalties push weights to zero: on Qwen2.5-0.5B the share of zero weights rises from \ZeroIntEight\% (int8) to
\ZeroLamHundred\% at $\lambda{=}100$, so DBQ prunes within the same cost model.

\begin{table*}[t]
\centering
\caption{Digits per weight (dig.) and WikiText-2 perplexity, GPTQ, calibration seed 0.}
\label{tab:main}
\small
\begin{tabular}{lrrrrrrrr}
\toprule
Scheme & \multicolumn{2}{c}{Qwen-0.5B} & \multicolumn{2}{c}{Qwen-1.5B} & \multicolumn{2}{c}{TinyLlama-1.1B} & \multicolumn{2}{c}{Qwen-3B} \\
\cmidrule(lr){2-3} \cmidrule(lr){4-5} \cmidrule(lr){6-7} \cmidrule(lr){8-9}
 & dig. & ppl & dig. & ppl & dig. & ppl & dig. & ppl \\
\midrule
FP & -- & 13.07 & -- & 9.26 & -- & 7.97 & -- & 8.03 \\
int8 (GPTQ) & 2.25 & 13.08 & 2.26 & 9.27 & 2.28 & 7.97 & 2.18 & 8.03 \\
\rowcolor{dbq}DBQ $\lambda{=}3$ & 1.67 & 13.14 & 1.67 & 9.29 & 1.70 & 7.98 & 1.60 & 8.05 \\
\rowcolor{dbq}DBQ $\lambda{=}10$ & 1.38 & 13.29 & 1.38 & 9.35 & 1.41 & 8.02 & 1.31 & 8.11 \\
\rowcolor{dbq}DBQ $\lambda{=}30$ & 1.11 & 13.72 & 1.11 & 9.55 & 1.14 & 8.17 & 1.05 & 8.26 \\
\rowcolor{dbq}DBQ $\lambda{=}100$ & 0.83 & 15.31 & 0.84 & 10.27 & 0.86 & 8.76 & 0.78 & 8.83 \\
int4 g128 & 1.02 & 14.33 & 1.04 & 9.81 & 1.05 & 8.30 & 1.00 & 8.42 \\
int4 per-ch. & 0.87 & 16.08 & 0.87 & 10.61 & 0.90 & 8.92 & 0.81 & 9.04 \\
int3 g128 & 0.63 & 25.29 & 0.64 & 13.65 & 0.65 & 10.87 & 0.62 & 10.91 \\
\bottomrule
\end{tabular}
\end{table*}

\subsection{DBQ against int4 at equal cost}
Table~\ref{tab:equal} reports the equal-cost comparison for every calibration seed. \textbf{Against per-channel int4}, DBQ has
lower perplexity in all \PcComparisons{} model, seed and corpus comparisons (WikiText-2 \PcGain\%, C4 \PcGainCfour\%), with
seed-to-seed spreads of a few tenths of a percent, and zero-shot accuracy from \ZsPc{} points. \textbf{Against int4 g128} in the
direct design, the two are level: WikiText-2 \GGain\%, C4 \GGainCfour\%, and zero-shot accuracy \ZsG{} points. The standard
error of the five-task average is about half a point, so only the 2.1-point gap on Qwen2.5-1.5B is clearly in g128's favour.
\textbf{In the grouped design}, DBQ beats g128 on every model and seed (\GGainGrouped\%) and per-channel int4 by \PcGainGrouped\%.
The gains shrink with model size (Qwen2.5-3B: \ThreeBPc\% against per-channel int4, \ThreeBGGrouped\% against g128 in the
grouped design), as larger models are easier to quantize, but the ranking is unchanged.

\begin{table}[t]
\centering
\caption{DBQ against int4 at equal hardware cost: perplexity change (\%, negative favours DBQ; mean$\pm$sd over three
calibration seeds, one for Qwen-3B) and zero-shot accuracy difference (points, seed 0, positive favours DBQ).}
\label{tab:equal}
\footnotesize
\setlength{\tabcolsep}{3.5pt}
\begin{tabular}{llrrrr}
\toprule
& & \multicolumn{2}{c}{Direct design} & Grouped & Zero-shot \\
\cmidrule(lr){3-4}
Model & vs.\ & Wiki (\%) & C4 (\%) & Wiki (\%) & (points) \\
\midrule
Qwen-0.5B & per-ch. & $-$5.9{\scriptsize$\pm$0.2} & $-$5.7{\scriptsize$\pm$0.4} & $-$6.7{\scriptsize$\pm$0.2} & +1.6 \\
 & g128 & $-$0.7{\scriptsize$\pm$0.3} & +0.1{\scriptsize$\pm$0.2} & $-$5.1{\scriptsize$\pm$0.3} & $-$0.2 \\
\addlinespace[2pt]
Qwen-1.5B & per-ch. & $-$4.0{\scriptsize$\pm$0.2} & $-$3.4{\scriptsize$\pm$0.1} & $-$4.7{\scriptsize$\pm$0.2} & +0.7 \\
 & g128 & $-$0.6{\scriptsize$\pm$0.1} & +0.2{\scriptsize$\pm$0.1} & $-$3.4{\scriptsize$\pm$0.1} & $-$2.1 \\
\addlinespace[2pt]
TinyLlama-1.1B & per-ch. & $-$2.8{\scriptsize$\pm$0.2} & $-$3.0{\scriptsize$\pm$0.8} & $-$3.5{\scriptsize$\pm$0.2} & +0.8 \\
 & g128 & +0.8{\scriptsize$\pm$0.4} & +0.5{\scriptsize$\pm$0.5} & $-$2.2{\scriptsize$\pm$0.1} & $-$0.4 \\
\addlinespace[2pt]
Qwen-3B & per-ch. & $-$3.1 & $-$2.2 & $-$3.7 & $-$0.6 \\
 & g128 & $-$0.7 & $-$0.3 & $-$2.9 & $-$0.2 \\
\bottomrule
\end{tabular}
\end{table}

Why does DBQ beat per-channel int4 but only tie g128 in the direct design? Int4's 15 values already have at most two digits;
what per-channel int4 lacks is resolution, which g128 recovers with fine-grained scales. DBQ recovers it by keeping the int8 grid
and spending digits where the Hessian says they matter. In the grouped design, the cost of a non-zero weight is about one input
regardless of its value, and DBQ's zeros become decisive.

\subsection{Ablation: error compensation is essential}
Table~\ref{tab:ablation} applies the same rounding rules with and without GPTQ. Without compensation, cost-aware rounding destroys
the model at $\lambda{=}100$; with it, the same digit count costs little. A hard one-digit budget (powers of two) remains far too
damaging even with compensation, which is why DBQ uses a penalty rather than a fixed format. We also tried scale search over 53
scale multipliers per channel; it moved points along the curve rather than below it. Replacing the digit penalty by a pure
zero-count penalty, which matches the grouped cost more closely, was not consistently better.

\begin{table}[t]
\centering
\caption{Error compensation on Qwen2.5-0.5B (perplexity; full precision \FpZeroFive).}
\label{tab:ablation}
\small
\begin{tabular}{lrrr}
\toprule
Setting & dig. & RTN & GPTQ \\
\midrule
$\lambda{=}10$ & 1.38 & 13.84 & 13.29 \\
$\lambda{=}30$ & 1.11 & 16.13 & 13.72 \\
$\lambda{=}100$ & 0.83 & 42.64 & 15.31 \\
$\le$2 digits & 1.82 & 13.27 & 13.15 \\
$\le$1 digit & 0.99 & 641.36 & 42.22 \\
\bottomrule
\end{tabular}
\end{table}

\subsection{Training-time DBQ}
We fine-tune Qwen2.5-0.5B with the quantizer in the loop (Section~\ref{sec:method}): 400 steps of $8{\times}1024$ WikiText-2
tokens, AdamW, learning rate $2\cdot10^{-5}$ with cosine decay, block linear weights only, and the same recipe without
quantization as a reference (Table~\ref{tab:qat}). DBQ at $\lambda{=}100$ uses fewer digits than per-channel int4
(\QatDigits{} vs.\ \QatPcDigits) and has \QatWiki\% WikiText-2 and \QatCfour\% C4 perplexity and \QatZs{} points zero-shot
accuracy relative to it. Between $\lambda{=}30$ and $100$, DBQ interpolated at g128's cost ties g128. The recipe specializes the
model to WikiText-2: C4 perplexity rises for every setting, including full precision, and every quantized model is worse on C4
than with post-training GPTQ. The experiment therefore shows that $\lambda$-rounding trains as easily as plain rounding and keeps
its ranking; a definitive training-time comparison needs broad training data.

\begin{table}[t]
\centering
\caption{Quantization-aware fine-tuning on Qwen2.5-0.5B.}
\label{tab:qat}
\small
\begin{tabular}{lrrrr}
\toprule
Setting & dig. & Wiki & C4 & ZS (\%) \\
\midrule
FP, fine-tuned & -- & 11.70 & 24.23 & 54.5 \\
\rowcolor{dbq}DBQ $\lambda{=}30$ & 1.109 & 12.24 & 26.37 & 53.6 \\
int4 g128 & 1.017 & 12.64 & 28.05 & 52.9 \\
\rowcolor{dbq}DBQ $\lambda{=}100$ & 0.830 & 13.44 & 31.37 & 52.7 \\
int4 per-ch. & 0.864 & 13.65 & 33.41 & 52.0 \\
\bottomrule
\end{tabular}
\end{table}

\section{Discussion and Limitations}
\textbf{Which hardware?} The cost model applies to weights implemented as logic. If a chip stores weights in mask ROM and reads
them into shared multipliers, every value costs about the same and the relevant cost is bits stored. Taalas has not published
its circuit, so we make no claim about its chip.

\textbf{Scope of the evidence.} Areas are from synthesis without placement, routing or timing. We do not model sharing of
sub-expressions across neurons (each input feeds many neurons), which da4ml-style optimization~\cite{da4ml2025} exploits and which
would lower all costs. The largest model has 3B parameters, the 3B results use one calibration seed, and calibration is on
WikiText-2 only. Activations are assumed to be 8-bit and are not quantized in the accuracy experiments. Our zero-shot scorer
reimplements lm-evaluation-harness's likelihood scoring.

\textbf{Against g128.} In the direct design DBQ and g128 tie; DBQ's case there rests on its free choice of operating point and on
g128's uncharged scale multipliers. Combining the two, DBQ's penalty on a group-scaled grid, is a natural next step.

\section{Conclusion}
When weights become circuits, their values have prices. DBQ puts those prices into GPTQ with one parameter and gives a
continuous trade between silicon and accuracy. On models up to 3B parameters it removes a quarter of int8's adder inputs almost
for free, beats per-channel int4 everywhere at equal cost, and beats group-wise int4 in a multiplier-sharing hardwired design.
Synthesis of real weights confirms the cost model.

\section*{Reproducibility}
All results, from quantization to synthesis, were produced on one desktop with an NVIDIA RTX 5080 (16\,GB) with open-source
tools; every number, table and figure in this paper is generated from the result files by a script. Code is available from the
author.

\bibliographystyle{IEEEtran}
\bibliography{refs}

@inproceedings{frantar2023gptq,
  author = {Elias Frantar and Saleh Ashkboos and Torsten Hoefler and Dan Alistarh},
  title = {{GPTQ}: Accurate Post-Training Quantization for Generative Pre-trained Transformers},
  booktitle = {International Conference on Learning Representations (ICLR)},
  year = {2023}, note = {arXiv:2210.17323}}

@inproceedings{frantar2022obq,
  author = {Elias Frantar and Dan Alistarh},
  title = {Optimal Brain Compression: A Framework for Accurate Post-Training Quantization and Pruning},
  booktitle = {Advances in Neural Information Processing Systems (NeurIPS)},
  volume = {35}, pages = {4475--4488}, year = {2022}}

@inproceedings{lin2024awq,
  author = {Ji Lin and Jiaming Tang and Haotian Tang and Shang Yang and Wei-Ming Chen and Wei-Chen Wang and Guangxuan Xiao and Xingyu Dang and Chuang Gan and Song Han},
  title = {{AWQ}: Activation-aware Weight Quantization for On-Device {LLM} Compression and Acceleration},
  booktitle = {Proceedings of Machine Learning and Systems (MLSys)},
  year = {2024}}

@inproceedings{li2020apot,
  author = {Yuhang Li and Xin Dong and Wei Wang},
  title = {Additive Powers-of-Two Quantization: An Efficient Non-uniform Discretization for Neural Networks},
  booktitle = {International Conference on Learning Representations (ICLR)},
  year = {2020}}

@inproceedings{elhoushi2021deepshift,
  author = {Mostafa Elhoushi and Zihao Chen and Farhan Shafiq and Ye Henry Tian and Joey Yiwei Li},
  title = {{DeepShift}: Towards Multiplication-Less Neural Networks},
  booktitle = {IEEE/CVF Conference on Computer Vision and Pattern Recognition Workshops (CVPRW)},
  pages = {2359--2368}, year = {2021}}

@inproceedings{you2024shiftaddllm,
  author = {Haoran You and Yipin Guo and Yichao Fu and Wei Zhou and Huihong Shi and Xiaofan Zhang and Souvik Kundu and Amir Yazdanbakhsh and Yingyan Celine Lin},
  title = {{ShiftAddLLM}: Accelerating Pretrained {LLMs} via Post-Training Multiplication-Less Reparameterization},
  booktitle = {Advances in Neural Information Processing Systems (NeurIPS)},
  year = {2024}}

@inproceedings{potptq2025,
  author = {Xinyu Wang and Vahid Partovi Nia and Peng Lu and Jerry Huang and Xiao-Wen Chang and Boxing Chen and Yufei Cui},
  title = {{PoT-PTQ}: Two-Step Power-of-Two Post-Training for {LLMs}},
  booktitle = {European Conference on Artificial Intelligence (ECAI)},
  publisher = {IOS Press}, year = {2025}}

@inproceedings{fpot2026,
  author = {Sunghyun Wee and Geunjae Choi and Hyeonjin Kim and Suyoung Kim and Nojun Kwak},
  title = {Fractional Power-of-Two Quantization for Efficient and Effective Multiplier-Free {LLM} Inference},
  booktitle = {Advances in Neural Information Processing Systems (NeurIPS)},
  year = {2026}, note = {arXiv:2610.21257}}

@inproceedings{juneja2025halo,
  author = {Rohan Juneja and Shivam Aggarwal and Safeen Huda and Tulika Mitra and Li-Shiuan Peh},
  title = {{HALO}: Hardware-Aware Quantization with Low Critical-Path-Delay Weights for {LLM} Acceleration},
  booktitle = {Proceedings of the AAAI Conference on Artificial Intelligence},
  volume = {40}, number = {27}, pages = {22472--22481}, year = {2026}}

@article{twig2026,
  author = {Ammar Ali and Stamatis Lefkimmiatis},
  title = {Every Weight Is a Path of Shared Discrete Decisions},
  journal = {arXiv preprint arXiv:2610.31931}, year = {2026}}

@article{caxcnn,
  author = {Mohsin Riaz and Rehan Hafiz and Salman Abdul Khaliq and Muhammad Faisal and Hafiz Talha Iqbal and Mohsen Ali and Muhammad Shafique},
  title = {{CAxCNN}: Towards the Use of Canonic Sign Digit Based Approximation for Hardware-Friendly Convolutional Neural Networks},
  journal = {IEEE Access}, volume = {8}, pages = {127014--127021}, year = {2020}}

@article{retrainless,
  author = {Jaewoong Choi and Byeong Yong Kong and In-Cheol Park},
  title = {Retrain-Less Weight Quantization for Multiplier-Less Convolutional Neural Networks},
  journal = {IEEE Transactions on Circuits and Systems I: Regular Papers},
  volume = {67}, number = {3}, pages = {972--982}, year = {2020}}

@article{voronenko2007mcm,
  author = {Yevgen Voronenko and Markus P{\"u}schel},
  title = {Multiplierless Multiple Constant Multiplication},
  journal = {ACM Transactions on Algorithms}, volume = {3}, number = {2}, pages = {11}, year = {2007}}

@inproceedings{umuroglu2020logicnets,
  author = {Yaman Umuroglu and Yash Akhauri and Nicholas James Fraser and Michaela Blott},
  title = {{LogicNets}: Co-Designed Neural Networks and Circuits for Extreme-Throughput Applications},
  booktitle = {International Conference on Field-Programmable Logic and Applications (FPL)},
  pages = {291--297}, year = {2020}}

@inproceedings{wang2019lutnet,
  author = {Erwei Wang and James J. Davis and Peter Y. K. Cheung and George A. Constantinides},
  title = {{LUTNet}: Rethinking Inference in {FPGA} Soft Logic},
  booktitle = {IEEE International Symposium on Field-Programmable Custom Computing Machines (FCCM)},
  pages = {26--34}, year = {2019}}

@article{duarte2018hls4ml,
  author = {Javier Duarte and others},
  title = {Fast Inference of Deep Neural Networks in {FPGAs} for Particle Physics},
  journal = {Journal of Instrumentation}, volume = {13}, number = {07}, pages = {P07027}, year = {2018}}

@inproceedings{sun2024hgq,
  author = {Chang Sun and Zhiqiang Que and Thea K. {\AA}rrestad and Vladimir Loncar and Jennifer Ngadiuba and Wayne Luk and Maria Spiropulu},
  title = {{HGQ}: High Granularity Quantization for Real-time Neural Networks on {FPGAs}},
  booktitle = {ACM/SIGDA International Symposium on Field Programmable Gate Arrays (FPGA)},
  pages = {79--91}, year = {2026}}

@article{da4ml2025,
  author = {Chang Sun and Zhiqiang Que and Vladimir Loncar and Wayne Luk and Maria Spiropulu},
  title = {da4ml: Distributed Arithmetic for Real-time Neural Networks on {FPGAs}},
  journal = {ACM Transactions on Reconfigurable Technology and Systems},
  volume = {19}, number = {1}, pages = {13}, year = {2026}}

@inproceedings{armeniakos2022cross,
  author = {Giorgos Armeniakos and Georgios Zervakis and Dimitrios Soudris and Mehdi B. Tahoori and J{\"o}rg Henkel},
  title = {Cross-Layer Approximation for Printed Machine Learning Circuits},
  booktitle = {Design, Automation and Test in Europe Conference (DATE)},
  year = {2022}}

@article{armeniakos2023codesign,
  author = {Giorgos Armeniakos and Georgios Zervakis and Dimitrios Soudris and Mehdi B. Tahoori and J{\"o}rg Henkel},
  title = {Co-Design of Approximate Multilayer Perceptron for Ultra-Resource Constrained Printed Circuits},
  journal = {IEEE Transactions on Computers}, year = {2023}}

@inproceedings{kung2020term,
  author = {H. T. Kung and Bradley McDanel and Sai Qian Zhang},
  title = {Term Quantization: Furthering Quantization at Run Time},
  booktitle = {International Conference for High Performance Computing, Networking, Storage and Analysis (SC)},
  pages = {1--16}, year = {2020}}

@article{faraone2020addnet,
  author = {Julian Faraone and Martin Kumm and Martin Hardieck and Peter Zipf and Xueyuan Liu and David Boland and Philip H. W. Leong},
  title = {{AddNet}: Deep Neural Networks Using {FPGA}-Optimized Multipliers},
  journal = {IEEE Transactions on Very Large Scale Integration (VLSI) Systems},
  volume = {28}, number = {1}, pages = {115--128}, year = {2020}}

@article{hnlpu2025,
  author = {Yang Liu and Yi Chen and Yongwei Zhao and Yifan Hao and Zifu Zheng and Weihao Kong and others},
  title = {Hardwired-Neurons Language Processing Units as General-Purpose Cognitive Substrates},
  journal = {arXiv preprint arXiv:2508.16151}, year = {2025}}

@article{ita2025,
  author = {Fang Li},
  title = {The Immutable Tensor Architecture: A Pure Dataflow Approach for Secure, Energy-Efficient {AI} Inference},
  journal = {arXiv preprint arXiv:2511.22889}, year = {2025}}

@misc{taalas2026,
  author = {Volker Zota},
  title = {{AI} inference cast in silicon: {Taalas} announces {HC1} chip},
  howpublished = {heise online, \url{https://heise.de/-11185112}},
  month = feb, year = {2026}}

@misc{wolf2013yosys,
  author = {Claire Wolf},
  title = {Yosys Open {SYnthesis} Suite},
  howpublished = {\url{https://yosyshq.net/yosys/}}}

@inproceedings{brayton2010abc,
  author = {Robert Brayton and Alan Mishchenko},
  title = {{ABC}: An Academic Industrial-Strength Verification Tool},
  booktitle = {Computer Aided Verification (CAV)}, series = {LNCS},
  volume = {6174}, pages = {24--40}, publisher = {Springer}, year = {2010}}

@misc{nangate45,
  author = {{Silvaco (formerly Nangate)}},
  title = {{Nangate} 45nm Open Cell Library},
  howpublished = {\url{https://www.eda.ncsu.edu/freepdk/freepdk45/}}}

@misc{gao2024lmeval,
  author = {Leo Gao and Jonathan Tow and Baber Abbasi and Stella Biderman and Sid Black and Anthony DiPofi and Charles Foster and Laurence Golding and Jeffrey Hsu and Alain Le Noac'h and Haonan Li and Kyle McDonell and Niklas Muennighoff and Chris Ociepa and Jason Phang and Laria Reynolds and Hailey Schoelkopf and Aviya Skowron and Lintang Sutawika and Eric Tang and Anish Thite and Ben Wang and Kevin Wang and Andy Zou},
  title = {A Framework for Few-Shot Language Model Evaluation},
  howpublished = {Zenodo, \url{https://zenodo.org/records/10256836}},
  year = {2023}}

@article{merity2017wikitext,
  author = {Stephen Merity and Caiming Xiong and James Bradbury and Richard Socher},
  title = {Pointer Sentinel Mixture Models},
  journal = {arXiv preprint arXiv:1609.07843}, year = {2016}}

@article{raffel2020c4,
  author = {Colin Raffel and Noam Shazeer and Adam Roberts and Katherine Lee and Sharan Narang and Michael Matena and Yanqi Zhou and Wei Li and Peter J. Liu},
  title = {Exploring the Limits of Transfer Learning with a Unified Text-to-Text Transformer},
  journal = {Journal of Machine Learning Research}, volume = {21}, number = {140}, pages = {1--67}, year = {2020}}

@article{qwen25,
  author = {{Qwen Team}},
  title = {{Qwen2.5} Technical Report},
  journal = {arXiv preprint arXiv:2412.15115}, year = {2024}}

@article{zhang2024tinyllama,
  author = {Peiyuan Zhang and Guangtao Zeng and Tianduo Wang and Wei Lu},
  title = {{TinyLlama}: An Open-Source Small Language Model},
  journal = {arXiv preprint arXiv:2401.02385}, year = {2024}}

@article{bengio2013ste,
  author = {Yoshua Bengio and Nicholas L{\'e}onard and Aaron Courville},
  title = {Estimating or Propagating Gradients Through Stochastic Neurons for Conditional Computation},
  journal = {arXiv preprint arXiv:1308.3432}, year = {2013}}

\end{document}